%% file: main.tex
\documentclass[acmtog]{acmart}

\usepackage{booktabs} 

\usepackage[ruled]{algorithm2e} 

\SetAlFnt{\small}
\SetAlCapFnt{\small}
\SetAlCapNameFnt{\small}
\SetAlCapHSkip{0pt}

\acmJournal{TOG}

\copyrightyear{2026}
\acmYear{2026}
\setcopyright{cc}
\setcctype{by}
\acmConference[SA Conference Papers '26]{SIGGRAPH Asia 2026 Conference Papers}{December 01--04, 2026}{Kuala Lumpur, Malaysia}
\acmBooktitle{SIGGRAPH Asia 2026 Conference Papers (SA Conference Papers '26), December 01--04, 2026, Kuala Lumpur, Malaysia}
\acmDOI{10.1145/3829340.3842198}
\acmISBN{979-8-4007-2842-6/2026/12}

\usepackage[utf8]{inputenc} 
\usepackage[T1]{fontenc}    
\usepackage{hyperref}       
\usepackage{url}            
\usepackage{booktabs}       
\usepackage{amsfonts}       
\usepackage{nicefrac}       
\usepackage{microtype}      
\usepackage{xcolor}         
\usepackage{amsmath}        
\usepackage{cleveref}       
\usepackage{colortbl}       
\usepackage{graphicx}       
\usepackage{makecell}       
\usepackage{multirow}       
\usepackage{bbm}            
\usepackage{subcaption}

\begin{document}
\title{VoLoDSplat: Voxel-based Hierarchical Feed-forward Gaussian Splatting}

\author{Yuru Xiao}
\orcid{0009-0001-8631-5892}
\affiliation{%
  \institution{Assisted and Intelligent Driving, NIO}
  \city{Shanghai}
  \country{China}
}
\affiliation{%
  \institution{Harbin Institute of Technology}
  \city{Harbin}
  \country{China}
}
\email{hitxyr@stu.hit.edu.cn}

\author{Qiaowei Miao}
\orcid{0000-0002-8538-0342}
\affiliation{%
  \institution{Assisted and Intelligent Driving, NIO}
  \city{Shanghai}
  \country{China}
}
\affiliation{%
  \institution{Zhejiang University}
  \city{Hangzhou}
  \country{China}
}
\email{qiaoweimiao@zju.edu.cn}

\author{Kui Jiang}
\orcid{0000-0002-4055-7503}
\affiliation{%
  \institution{Harbin Institute of Technology}
  \city{Harbin}
  \country{China}
}
\email{jiangkui@hit.edu.cn}

\author{Xianming Liu}
\authornote{Corresponding authors.}
\orcid{0000-0002-8857-1785}
\affiliation{%
  \institution{Harbin Institute of Technology}
  \city{Harbin}
  \country{China}
}
\email{csxm@hit.edu.cn}

\author{Sheng Yang}
\authornotemark[1]
\orcid{0000-0001-8295-1552}
\affiliation{%
  \institution{Assisted and Intelligent Driving, NIO}
  \city{Shanghai}
  \country{China}
}
\email{shengyang93fs@gmail.com}

\begin{abstract}
    Feed-forward Gaussian Splatting has significantly enhanced reconstruction efficiency by predicting Gaussian primitives in a single pass.However, deploying these models in unbounded, urban-scale environments exposes a critical depth-resolution dilemma: uniform spatial voxelization either causes severe sampling aliasing in distant views or incurs prohibitive memory overhead and rendering bottlenecks due to an overwhelming number of redundant primitives. To break this bottleneck, we present VoLoDSplat, the first voxel-based feed-forward framework that natively generates a hierarchical Level-of-Detail (LoD) representation without per-scene optimization. Our core insight is an information-theoretic densification strategy: rather than indiscriminately processing the entire volume, the network dynamically gates spatial densification by evaluating localized feature variance, allocating computational resources strictly to regions with intricate geometric structures. Coupled with a localized cross-level aggregation mechanism, VoLoDSplat intrinsically resolves cross-level spatial conflicts in a single pass. Extensive evaluations on indoor and large-scale outdoor datasets demonstrate that VoLoDSplat successfully transitions feed-forward reconstruction from bounded scenes to on-the-fly, industrial-grade urban simulations, achieving state-of-the-art photometric quality and supports high-fidelity real-time rendering. Code and data for this paper are at https://github.com/pulangk97/VoLoDSplat.
\end{abstract}

%
%


%
%


\begin{teaserfigure}
\includegraphics[width=\textwidth]{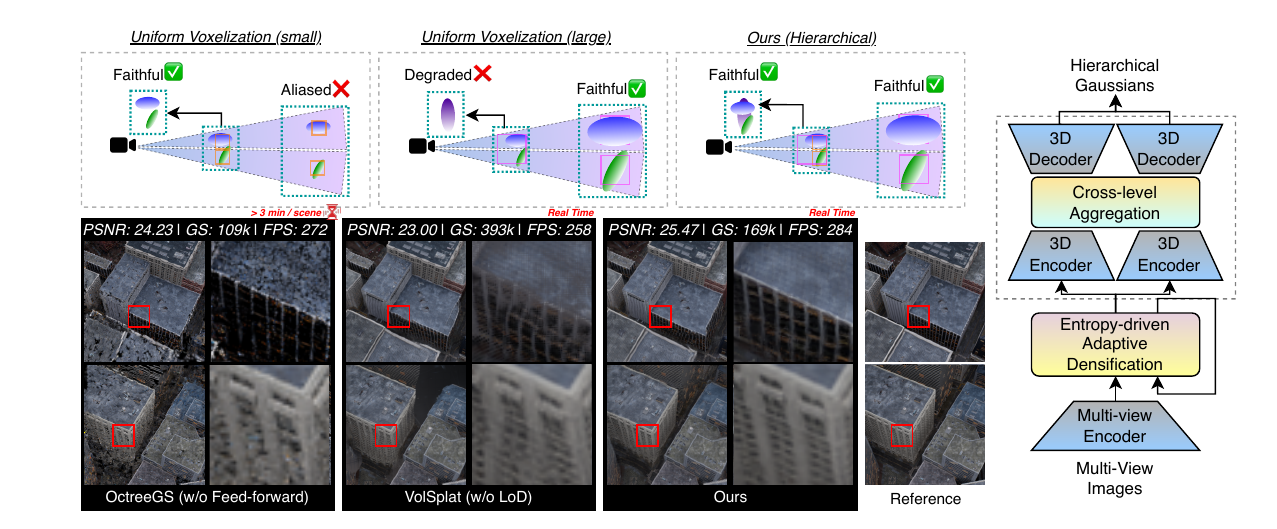}
\caption{We present VoLoDSplat, a hierarchical feed-forward 3DGS framework. {By adaptively allocating spatial density based on {localized feature variance}, VoLoDSplat {effectively} resolves the depth-resolution dilemma of uniform voxelization}. This memory-efficient Level-of-Detail (LoD) representation drastically reduces redundant Gaussians to unlock faster rendering. Remarkably, our single-pass approach achieves high-fidelity photometric quality that even surpasses per-scene optimization methods requiring minutes of offline training, effectively enabling on-the-fly, urban-scale simulations.}
\label{fig:teaser}
\end{teaserfigure}

\maketitle

\input{secs/sec1_intro}
\input{secs/sec2_rel}
\input{secs/sec3_method}
\input{secs/sec4_eval}
\input{secs/sec5_conclusion}

\begin{acks}
This work was supported by the Key Science \& Technology Project of
Anhui Province under Grant No. 202523f12050009. Additionally, this work
was financially supported by the National Natural Science Foundation
of China under Grant Nos. 62525107 and 62501189.
\end{acks}

\bibliographystyle{ACM-Reference-Format}
\bibliography{main}

\input{secs/secN_figures}


\end{document}

%% file: secs/sec1_intro.tex
\section{Introduction}
\label{sec:intro}

The emergence of 3D Gaussian Splatting (3DGS)~\cite{Kerbl20233dgs} has catalyzed a paradigm shift in real-time, photorealistic novel view synthesis~\cite{yan2024street, nvidia2025cosmos, zhang2026diffusionharmonizer, yu2026streetforward}. To bypass the prohibitive computational costs of per-scene optimization, recent research has rapidly advanced toward generalizable, feed-forward 3DGS frameworks~\cite{david2024pixelsplat, chen2024mvsplat, xu2025depthsplat, he2026dynamicvggt, wang2025volsplat, jiang2025AnySplat}. Among these approaches, pixel-aligned methods suffer from severe {misalignment and unorganized spatial allocation of Gaussian primitives, whereas voxel-aligned architectures have emerged as a more practical choice for structured reconstruction}~\cite{wang2025volsplat, jiang2025AnySplat}. By anchoring free-space features within  3D grids, these methods mitigate geometric inconsistencies and establish a robust baseline for Gaussian reconstruction.


Despite these critical advancements, existing voxel-based feed-forward models face a sampling aliasing issue and rendering efficiency bottleneck. {Relying on a fixed voxel-size hyper-parameter is inherently insufficient for modeling complex scenes with dynamic structural densities.} Specifically, {projecting features into a uniform voxel grid} results in an inconsistent distribution of anchor density relative to depth. Small voxel sizes, while preserving high-resolution details, lead to spatial under-sampling and lose the water-tight characteristics in distant regions; conversely, large voxel sizes degrade visual fidelity in proximal areas. This limitation becomes particularly pronounced in large-scale, urban-level scenes encountering a large depth span. {Furthermore, the absence of spatial Level-of-Detail (LoD) modeling forces an overwhelming number of redundant Gaussians into the rasterization pipeline regardless of their distance from the camera (\Cref{fig:teaser}). This naive uniform allocation severely compromises memory efficiency during the reconstruction phase and strictly limits real-time rendering speed.}

While the research community has successfully incorporated LoD into iterative per-scene optimization methods (e.g., Hierarchical-3DGS~\cite{kerbl2024hierarhical}, Octree-GS~\cite{ren2024octree}, and CityGaussian~\cite{liu2024citygaussian}), natively transplanting such structural hierarchies into a feed-forward neural network is highly non-trivial. {First, the concurrent extraction and processing of dense multi-level features across a 3D volume typically incurs an $O(2^LN)$ extra memory and computational overhead, rendering single-pass inference intractable}. Second, unlike per-scene optimization that iteratively adjusts Gaussian properties to resolve spatial conflicts, a feed-forward model must explicitly aggregate multi-level features and resolve spatial overlaps in a single pass to prevent cross-level Gaussian competition. Bridging the gap between efficient {single-pass feed-forward} prediction and the scalability of LoD representations thus remains an unresolved and formidable frontier.


To surmount this barrier, we present VoLoDSplat, the first voxel-based feed-forward 3DGS framework, to the best of our knowledge, successfully equipped with intrinsic LoD capabilities. VoLoDSplat is engineered to generate a hierarchical Gaussian representation in a single forward pass, enabling scalable, distance-adaptive reconstruction and rendering. To circumvent the computational bottlenecks associated with dense multi-level voxelization, we propose a novel \textit{Entropy-Driven Adaptive Densification} module. Rather than indiscriminately subdividing the entire spatial grid, this module dynamically evaluates the information entropy of aggregated features within each coarse voxel. It adaptively triggers spatial densification strictly in regions exhibiting high structural complexity or geometric variance, {effectively transforming dense grid operations into a sparse, highly optimized feature hierarchy}.
Furthermore, to effectively aggregate fine-level spatial structures into coarse-level Gaussian features, we design a \textit{Hierarchical Gaussian Decoder} equipped with a \textit{Cross-Level Aggregation} mechanism that facilitates explicit feature interaction across different LoD scales within localized spatial windows. 
By supervising the cumulative Gaussian outputs against ground-truth images, VoLoDSplat learns a harmonious structural hierarchy, and thus 
effectively mitigates cross-level Gaussian competition, yielding smoother photometric transitions and superior local appearance reconstruction, particularly under large depth-span views.

In summary, our main contributions are as follows:

\begin{itemize}
  \item {We introduce VoLoDSplat, the first voxel-based feed-forward 3D Gaussian Splatting framework that natively predicts multi-level Gaussians in a single pass, enabling optimization-free Level-of-Detail {reconstruction and rendering}}.
  \item We propose an Entropy-Driven Adaptive Densification strategy that efficiently identifies regions requiring refinement through localized feature-variance estimation. Together with Cross-Level Aggregation, it explicitly fuses complementary features across multiple levels to alleviate spatial occlusions.
  \item Extensive evaluations demonstrate that VoLoDSplat consistently surpasses state-of-the-art feed-forward baselines in photometric quality across diverse benchmarks.
  Notably, our method exhibits state-of-the-art rendering speed, particularly when navigating massive, complex environments. 
  
\end{itemize}

%% file: secs/sec2_rel.tex
\section{Related Work}
\label{sec:related}

\subsection{Feed-Forward 3D Gaussian Splatting}

3D Gaussian Splatting (3DGS) \cite{Kerbl20233dgs} achieves state-of-the-art novel view synthesis but requires computationally expensive, iterative per-scene optimization, limiting its deployment in dynamic or instantaneous applications. To address this, recent research has gravitated toward generalizable, feed-forward architectures {\cite{wang2024freesplat, chen2025longlrm, chen2024lara, chen2021mvsnerf, yu2021pixelnerf}}. Early frameworks, such as PixelSplat \cite{david2024pixelsplat}, MVSplat \cite{chen2024mvsplat}, and DepthSplat \cite{xu2025depthsplat}, attempt to regress 3D representations directly from sparse image pairs using pixel-aligned back-projection. However, these unstructured, pixel-aligned representations suffer from redundant points, inherently causing spatial misalignment across views.


To resolve these geometric contradictions, recent methods have introduced structured spatial priors. AnySplat \cite{jiang2025AnySplat} and VolSplat \cite{wang2025volsplat} pioneer the voxel-aligned feed-forward paradigm by anchoring back-projected 2D features onto a regular 3D grid. 
Despite these rapid advancements in spatial scalability, a critical architectural limitation persists: \textit{the aforementioned feed-forward models are inherently single-scale}. By generating uniformly dense Gaussian primitives across the entire scene volume, these models suffer from two primary drawbacks: 1) they conflict with the conventional 3DGS optimization pipeline, which adaptively allocates Gaussians based on local information richness; and 2) this uniform densification leads to prohibitive memory overhead and rendering bottlenecks when scaling to massive, urban-level environments. SparseSplat \cite{zhang2026sparssplat} challenges the uniform voxelization paradigm by incorporating a point aggregation architecture with an entropy-aware pixel sampling strategy for adaptive Gaussian allocation. However, its lack of a hierarchical representation makes it difficult to strike an optimal balance between rendering quality and computational efficiency.



\subsection{Level-of-Detail for 3D Gaussian Splatting}

Level-of-Detail (LoD) is a cornerstone concept in computer graphics, originally conceived to mitigate aliasing and enhance rendering efficiency. Recognizing the inherent memory and scalability constraints of standard 3DGS in expansive environments --- such as urban CityScapes \cite{cordts2016cityscapes} and autonomous driving simulations \cite{zeng2025sss,yan2024street} --- recent research has sought to integrate LoD mechanisms into scene representations. For instance, Octree-GS \cite{ren2024octree} and Hierarchical-3DGS \cite{kerbl2024hierarhical} implement hierarchical tree topologies that either refine finer levels according to gradient thresholds or aggregate fine-grained leaf Gaussians into representative parent nodes. Alternatively, FLOD \cite{seo2025flod} and LODGE \cite{Kulhanek2025lodge} adopt distance-adaptive 3D low-pass filters, building upon Mip-Splatting \cite{yu2024mip} to establish multi-level structures. To further eliminate popping artifacts and LoD aliasing, contemporary approaches like CLoD-GS \cite{cheng2026clodgs} and MGS \cite{guo2026matryoshka} emphasize the construction of continuous LoD frameworks.

Despite these advancements, existing methods are predominantly tailored for the per-scene optimization paradigm of 3DGS, rendering them inapplicable to feed-forward Gaussian Splatting architectures. While $M^3$ \cite{ren2026m} and ARTDECO \cite{li2025artdeco} utilize feed-forward networks (e.g., VGGT \cite{wang2025vggt}) as initialization modules for LoD-structured Gaussians, they still necessitate subsequent post-optimization and fall short of generating a complete LoD hierarchy in a single inference pass. {HiSplat \cite{tang2025hisplat} avoids iterative optimization but constructs the hierarchy by sequentially applying a feed-forward, error-aware decoder at each level, leading to substantial computational overhead.} In contrast, our method infers hierarchical Gaussians in a single forward pass without any iterative optimization process.

%% file: secs/sec3_method.tex
\section{VoLoDSplat}
\label{sec:method}

\begin{figure*}[!htp]
    \includegraphics[width=0.9\textwidth]{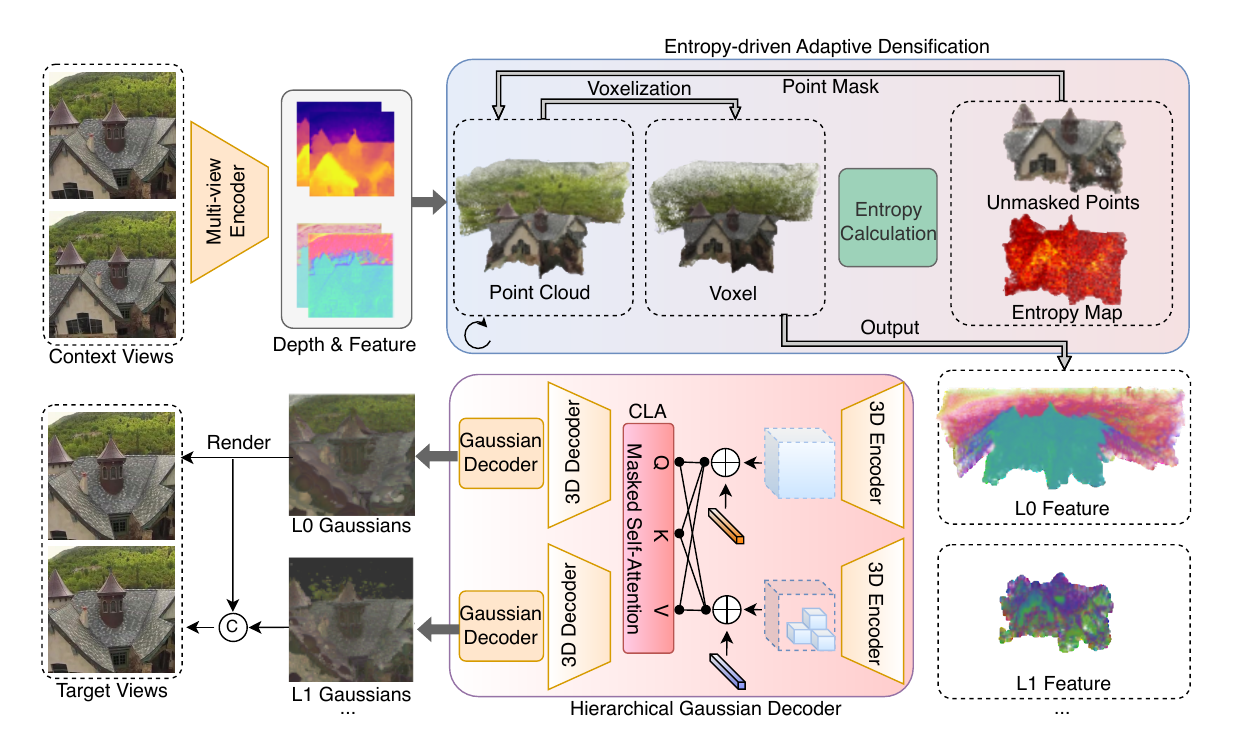}
    \caption{\textbf{Overall architecture of VoLoDSplat.} {Processing features from a Multi-view Encoder, our \textbf{Entropy-Driven Adaptive Densification} evaluates feature variance to dynamically gate spatial densification, propagating only unmasked points in complex regions to finer levels. Within the \textbf{Hierarchical Gaussian Decoder}, Cross-Level Aggregation leverages masked self-attention to aggregate cross-level context, intrinsically resolving spatial conflicts. Finally, 3D and Gaussian Decoders generate Hierarchical Gaussians for primitive-efficient high-fidelity rendering.}}
    \label{fig:architecture}
\end{figure*}

To build such a framework natively predicting voxel-aligned LoD representations within a single forward pass, as illustrated in \Cref{fig:architecture}, our pipeline comprises three core components: (1) an Entropy-Driven Adaptive Densification module designed to extract compact hierarchical voxel features {based on structural complexity}, thereby avoiding the computational explosion that arises when processing multi-level features; (2) a hierarchical Gaussian decoder featuring a Cross-Level Aggregation mechanism, which we design to explore the relationships between spatial structures across different levels based on the geometry features extracted from (1), enabling memory-efficient aggregation of cross-level features {to intrinsically resolve spatial conflicts}; and (3) a Residual Gaussian representation supervised by a multi-level rendering loss decoded from (2) to establish a coarse-to-fine hierarchical structure {for primitive-efficient, ultra-fast rendering}.


\subsection{Entropy-Driven Adaptive Densification}
\label{subsec:entropy_voxel}


{In massive unbounded environments, spatial information density is intrinsically non-uniform. Vast textureless or planar regions require minimal representational bandwidth, whereas areas with complex geometric topologies demand concentrated primitives to maintain high-fidelity rendering}. Naively extending voxel-based feed-forward networks to process multi-level features indiscriminately across the entire volume introduces prohibitive computational overhead. To alleviate this bottleneck, we propose an Entropy-Driven Adaptive Densification strategy{, which autonomously allocates computational resources based purely on the localized variance of the extracted features}, ensuring that fine-grained LoD levels are instantiated exclusively where rendering precision is necessitated.


Initially, we derive depth and image features from a multi-view encoder, leveraging the architecture of DepthSplat \cite{xu2025depthsplat}. 
These image features are then back-projected from the 2D image plane into 3D space. 
Given the resulting 3D point cloud, we establish a hierarchy of 
{$L_{\{0, \dots, N-1\}}$} LoD layers 
, bounded by the near and far planes of the camera frustum. 
The scene is initialized at the coarsest level ($L_0$), yielding a set of base anchor points. 
Rather than uniformly densifying these voxels into finer resolutions, we evaluate the localized feature variance to gate the densification process. 
Specifically, for the $i$-th voxel $V_i$ containing point features $\{F_i^j\}$, we calculate the discrete feature entropy $H_i$:
\begin{equation}
H_i = - \sum_j \hat{s}_i^j \log_2(\hat{s}_i^j),
\label{equ:entropy}
\end{equation}
where $j$ denotes the index of the point feature within the $i$-th voxel, and $\hat{s}_i^j$ represents the temperature-scaled softmax probability. This probability is derived from the cosine similarity between each individual point feature $F_i^j$ and the corresponding mean anchor feature $F_i$ of the voxel, as shown in Eq. \ref{equ:similar}. The temperature hyperparameter $\tau$, which controls the sharpness of the similarity distribution, is set to 0.1 to prevent over-smoothing of the feature variance. 


\begin{equation}
    \hat{s}_i^j = \frac{e^{s_i^j/ \tau}}{\Sigma_je^{s_i^j / \tau}} ,~ s_i^j = \frac{F_i \cdot F_i^j}{|F_i||F_i^j|}
    \label{equ:similar}
\end{equation}

Spatial densification is instantiated exclusively when $H_i > \gamma$, where $\gamma$ represents a variance threshold adaptively derived from the top-$K$ 
voxel entropy. 
By imposing this entropy-based constraint, VoLoDSplat effectively prunes redundant low-frequency regions while selectively densifying regions with intricate geometric structures. 
Specifically, points residing within voxels whose entropy falls below the threshold are suppressed via a masking operator {$M_i^j = \mathbbm{1}(H_i \le \gamma)$}. 
Conversely, unmasked points exhibiting high structural complexity are propagated to the subsequent densification cycle for multi-level refinement. 
The average-pooled feature $F_i$ is then extracted to represent the voxel characteristics at the current hierarchy. 
This entropy-driven strategy effectively transforms conventional dense grid operations into a sparse, highly optimized octree feature hierarchy. 
The resulting multi-level voxel features, denoted as $\{F_i\}_{l}$, are subsequently channeled to the {Hierarchical Gaussian Decoder} for further integration.

\subsection{Hierarchical Gaussian Decoder}
\label{subsec:cross_attn}

Current iterative optimization methods grow sub-level Gaussians based on the gradient amplitude and direction of coarse-level Gaussians \cite{ren2024octree}. However, applying a feed-forward method that treats the extracted multi-level features in isolation overlooks the inherent photometric and spatial geometry correlations across levels{, probably triggering severe cross-level Gaussian competition and rendering artifacts}.
To bridge this gap, we propose a Hierarchical Gaussian Decoder equipped with a Cross-Level Aggregation (CLA) mechanism, specifically engineered to exploit the local spatial hierarchy of voxels with high computational efficiency. {Rather than relying on iterative gradient updates to resolve spatial conflicts, this mechanism is specifically engineered to explicitly aggregate cross-level context, intrinsically harmonizing the LoD hierarchy and resolving spatial occlusions within a single inference step.}

Initially, the multi-level voxel features $\{F_i\}_{l=0}^K$ extracted in \Cref{subsec:entropy_voxel} are augmented with learnable level embeddings {(orange and blue cubes in \Cref{fig:architecture})} to facilitate level-aware predictions of Gaussian attributes. 
Subsequently, these augmented features are processed in parallel through a shared sparse 3D encoder to independently capture their respective local geometric structures. 
To effectively integrate cross-level information, we introduce a Cross-Level Aggregation module that anchors coarse voxel features to the geometric structures and appearance details of finer levels.
Specifically, we utilize the spatial boundaries of the coarsest level ($L_0$) voxels to define 3D local windows $\mathcal{W}_j$. 
Within each discrete window $\mathcal{W}_j$, we concatenate all level-wise anchor features $\{F_{i}\}_{l=0}^K$ and perform self-attention on the aggregated sequence. 
To accommodate the varying token counts resulting from our sparse entropy-based densification, we marshal these features into a unified matrix padded with specialized tokens. 
A masked self-attention mechanism is then applied within $\mathcal{W}_j$ to explicitly prevent information leakage from the padding tokens. 
This localized interaction ensures that high-frequency details are contextually grounded by their coarse parent structures while circumventing the quadratic computational complexity inherent in global attention. Finally, the multi-level aggregated features are concurrently fed into a shared 3D decoder and projected onto Gaussian attributes via a shared convolutional Gaussian decoder. The predicted Gaussian scale and offset are clamped to be consistent with the voxel size at each level.

\subsection{Residual LoD Alignment}
\label{subsec:residual_decode}

To guarantee that the generated Gaussians function cooperatively during distance-adaptive rendering, we enforce a strict residual-style LoD formulation. The effective Gaussians to be rendered at any specific level $i$, denoted as $\hat{G}_i$, are the aggregation of the primitives generated at the current level and all preceding coarser levels: {$\hat{G}_i \triangleq \{G_j\}_{j=0}^i$}. 
Crucially, to resolve spatial overlap between coarse parent Gaussians and fine child Gaussians, these primitives are strictly sorted by depth and alpha-blended during rasterization. Empowered by the multi-level rendering loss, the hierarchical Gaussian Decoder implicitly learns a scale-aware opacity decay: coarse primitives are optimized to remain semi-transparent or shrink in scale in regions dominated by fine-grained Gaussians, effectively preventing spatial occlusion and detail eclipsing. 


To explicitly optimize this hierarchy, we introduce a compound multi-level alignment loss. We render images of target pose from multi-level Gaussians $\hat{G}_i$ and align them with target ground-truth image $I_t$ . The photometric objective for level $i$ combines MSE, and LPIPS to preserve both pixel-level accuracy and structural high-frequency details:
\begin{equation}
\mathcal{L}_{rgb}^i = \lambda_1 \mathcal{L}_{MSE}\left(I_t, \hat{I}_i\right) + \lambda_2 \mathcal{L}_{LPIPS}\left(I_t, \hat{I}_i\right),
\label{equ:rgb_loss_i}
\end{equation}
where $\hat{I}_i = \text{Render}(\hat{G}_i)$, and $\lambda_1, \lambda_2$ serve as empirical balancing weights. The overall objective is defined as the average loss across all valid scales: $\mathcal{L}_{total} = \frac{1}{K+1}\sum_{i=0}^K \mathcal{L}_{rgb}^i$. By supervising the accumulated Gaussians against ground truth images via structural metrics, the lower-level Gaussian Decoder branches robustly capture foundational spatial layouts, while subsequent higher levels progressively inject fine-grained, high-frequency details.

%% file: secs/sec4_eval.tex
\section{Experiments}
\label{sec:experiments}



\subsection{Experimental Setup}
\label{subsec:exp_setup}

\subsubsection{Datasets}
We evaluate our method across a range of diverse and challenging scenarios. To ensure a fair comparison with existing feed-forward Gaussian Splatting benchmarks, we conduct training and evaluation on \textbf{RealEstate10K} \cite{zhou2018realestate}. We further leverage the \textbf{ACID} \cite{liu2021infinite} dataset to assess the model's out-of-domain generalization capability. To demonstrate the scalability of our approach to expansive urban environments and unbounded indoor scenes, we incorporate \textbf{MatrixCity} \cite{li2023matrixcity} and \textbf{ScanNet++} \cite{dai2017scannet}, evaluating the framework's robustness against complex topologies and significant depth variations.

\subsubsection{Baselines}
We compare VoLoDSplat against two categories of state-of-the-art methods: (a) \textit{Per-scene Optimization 3DGS}, including Octree-GS \cite{ren2024octree}, and MipSplatting \cite{yu2024mip}; (b) \textit{Feed-Forward 3DGS}, including pixel-aligned models (MVSplat \cite{chen2024mvsplat}, FreeSplat\cite{wang2024freesplat},  DepthSplat \cite{xu2025depthsplat},  {HiSplat \cite{tang2025hisplat}}) and voxel-aligned models (AnySplat \cite{jiang2025AnySplat}, VolSplat \cite{wang2025volsplat}). {Given the massive scale of RE10K and ACID (comprising 7039 and 1825 scenes, respectively), evaluating per-scene optimization baselines on the complete datasets is computationally prohibitive. Therefore, we uniformly sampled 2\% and 10\% of the scenes for their evaluation (denoted by *), respectively. In contrast, all feed-forward methods were rigorously evaluated on the full datasets.}

\subsubsection{Implementation Details}
VoLoDSplat is implemented based on the VolSplat \cite{wang2025volsplat} codebase. The number of LoD levels is set to $N=5$, with the minimum voxel size set to 0.001, aligning with the baseline VolSplat. The window size of the Hierarchical Gaussian Decoder is set to 0.016, which corresponds to the voxel size of the coarsest level. In all our experiments, the entropy threshold is set to the top 80\% value of the voxel entropy, such that we filter out 20\% of the voxels from the densification. We also exclude voxels containing only a single point from the densification process. {During rendering, appropriate Gaussian levels are dynamically selected according to viewing distance, preserving fine details for nearby regions while improving efficiency for distant regions. The LoD selection follows OctreeGS \cite{ren2024octree} and is based on camera-depth partitioning. Although the level switching is inherently discrete, popping artifacts are negligible because higher-level residual Gaussians primarily encode fine details with small screen-space footprints.}

The model is trained using the Adam optimizer with our compound multi-level rendering loss. For the RE10K, ACID, and Scannet datasets, we strictly follow the training settings of the VolSplat baseline to ensure a fair comparison. {Training is conducted on four NVIDIA H800 GPUs for 150K iterations with an input resolution of $256 \times 256$. The pretrained monocular depth encoder is kept frozen throughout training, while the parallel convolutional branch remains trainable to enable fine-grained geometric regression.} For the MatrixCity dataset, we train our method and the baseline methods on the five blocks of BigCity, while reserving the last block for testing. During training, we cluster the camera extrinsic and intrinsic parameters, and randomly sample context views and target views within each cluster. Following VolSplat, we set the numbers of context views and target views to 6 and 8, respectively, in all our experiments. The loss weights $\lambda_1$ and $\lambda_2$ are set to 1 and 0.05, respectively, following VolSplat. We have developed two variants of our method utilizing Depth Anything V2 \cite{yang2024depth} and Depth Anything V3 \cite{lin2025depth}, respectively. Unless otherwise specified, all ablation studies are conducted using our full model integrated with DepthAnythingV3 \cite{lin2025depth}.


\subsection{Comparison with State-of-the-Art}
\label{subsec:sota_comp}

\subsubsection{Quantitative Results}
Table~\ref{tab:quantitative_re10k} summarizes the reconstruction results on the RealEstate10K dataset. VoLoDSplat establishes a new state-of-the-art among feed-forward methods. Notably, our full model ($\hat{G}_4$) achieves a PSNR of 31.93, significantly outperforming the single-scale VolSplat baseline (31.07) {with an aligned mono-depth encoder Depth Anything V2 (with DA2)~\cite{yang2024depth}}. Furthermore, VoLoDSplat completely eclipses pixel-aligned methods like DepthSplat~\cite{xu2025depthsplat}, highlighting the superiority of structured multi-level voxel representation. 
To validate generalization, Table~\ref{tab:quantitative_acid}
extends our evaluation to ACID. Even in these geometrically complex scenes, VoLoDSplat maintains robust performance, proving that our entropy-driven densification captures intricate structural details without the catastrophic failure modes seen in single-scale architectures. 

\begin{table}[htbp]
\centering
\caption{\textbf{Quantitative comparison on RealEstate10K.} {By intrinsically resolving cross-level spatial conflicts through hierarchical feature aggregation, VoLoDSplat significantly outperforms both pixel-aligned and single-scale voxel-based feed-forward baselines, establishing a new state-of-the-art. (* denotes evaluating on a subset for per-scene optimization methods.)}}
\label{tab:quantitative_re10k}
\resizebox{0.9\linewidth}{!}{
\begin{tabular}{lcccc}
\toprule
\textbf{Method} & \textbf{Type} & \textbf{PSNR $\uparrow$} & \textbf{SSIM $\uparrow$} & \textbf{LPIPS $\downarrow$} \\
\midrule
MipSplatting* & Per-scene Opt. & 17.51 & 0.649 & 0.339 \\
Octree-GS* & Per-scene Opt. & \underline{30.63} & \underline{0.929} & \textbf{0.064} \\
\rowcolor{gray!10} \textbf{VoLoDSplat* (with DA3)} & \textbf{Feed-Forward (Voxel)} & \textbf{31.81} & \textbf{0.945} & \underline{0.072} \\
\midrule
PixelSplat & Feed-Forward (Pixel) & 28.95 & 0.900 & 0.163 \\
MVSplat & Feed-Forward (Pixel) & 29.13 & 0.924 & 0.091 \\
DepthSplat & Feed-Forward (Pixel) & 30.52 & 0.931 & 0.079 \\
{HiSplat} & {Feed-Forward (Pixel)} & {30.46} & {0.932} & {0.076} \\
AnySplat & Feed-Forward (Voxel) & 19.05 & 0.576 & 0.305 \\
VolSplat (with DA2) & Feed-Forward (Voxel) & 31.07 & 0.942 & 0.074 \\
\rowcolor{gray!10} \textbf{VoLoDSplat (with DA2)} & \textbf{Feed-Forward (Voxel)} & \underline{31.93} & \underline{0.947} & \underline{0.070} \\
\rowcolor{gray!10} \textbf{VoLoDSplat (with DA3)} & \textbf{Feed-Forward (Voxel)} & \textbf{32.37} & \textbf{0.951} & \textbf{0.065} \\
\bottomrule
\end{tabular}
}
\end{table}

\begin{table}[htbp]
\centering
\caption{\textbf{Quantitative comparison on the ACID dataset.} The consistent performance gains demonstrate that our {entropy-driven adaptive densification successfully generalizes to structurally complex and dynamic camera trajectories}, preventing the catastrophic sampling aliasing commonly seen in single-scale architectures.}
\label{tab:quantitative_acid}
\resizebox{0.9\linewidth}{!}{
\begin{tabular}{lcccc}
\toprule
\textbf{Method} & \textbf{Type} & \textbf{PSNR $\uparrow$} & \textbf{SSIM $\uparrow$} & \textbf{LPIPS $\downarrow$} \\
\midrule
MipSplatting* & Per-scene Opt. & 16.68 & 0.584 & 0.377 \\
Octree-GS* & Per-scene Opt. & \underline{32.44} & \underline{0.920} & \textbf{0.078} \\
\rowcolor{gray!10} \textbf{VoLoDSplat* (with DA3)} & \textbf{Feed-Forward (Voxel)} & \textbf{33.54} & \textbf{0.934} & \underline{0.088} \\
\midrule
MVSplat & Feed-Forward (Pixel) & 28.15 & 0.841 & 0.147 \\
DepthSplat & Feed-Forward (Pixel) & 28.37 & 0.847 & 0.141 \\
VolSplat (with DA2) & Feed-Forward (Voxel) & 32.14 & 0.918 & \underline{0.097} \\
\rowcolor{gray!10} \textbf{VoLoDSplat (with DA2)} & \textbf{Feed-Forward (Voxel)} & \underline{32.58} & \underline{0.919} & {0.099} \\
\rowcolor{gray!10} \textbf{VoLoDSplat (with DA3)} & \textbf{Feed-Forward (Voxel)} & \textbf{33.15} & \textbf{0.925} & \textbf{0.090} \\
\bottomrule
\end{tabular}
}
\end{table}




\begin{table}[htbp]
\centering
\caption{\textbf{Quantitative evaluation on massive urban (MatrixCity) and complex indoor (ScanNet) environments.} VoLoDSplat exhibits a {step-function improvement in large depth-span scenarios. This proves that distance-adaptive LoD modeling is critical for maintaining high-fidelity reconstruction in city-scale datasets.} 
}
\label{tab:quantitative_matrixcity_scannet}
\resizebox{\linewidth}{!}{
\begin{tabular}{l|ccc|ccc}
\toprule
\multirow{2}{*}{\textbf{Method}} & \multicolumn{3}{c|}{\textbf{MatrixCity}} & \multicolumn{3}{c}{\textbf{ScanNet}} \\
 & \textbf{PSNR $\uparrow$} & \textbf{SSIM $\uparrow$} & \textbf{LPIPS $\downarrow$} & \textbf{PSNR $\uparrow$} & \textbf{SSIM $\uparrow$} & \textbf{LPIPS $\downarrow$} \\
\midrule
MipSplatting & 18.02 & 0.478 & 0.607 & 18.85 & 0.691 & 0.413\\
Octree-GS & \underline{24.23} & \underline{0.673} & \underline{0.290} & 27.29 & 0.855 & 0.143 \\
\midrule
FreeSplat & 23.96 & 0.609 & 0.317 &  27.45 &  0.829 & 0.222 \\
AnySplat  & 18.54 & 0.384 & 0.435 &  19.45 & 0.626 &  0.344 \\
VolSplat & 23.00 & 0.562 & 0.322 & \underline{28.30} & \underline{0.908} & \underline{0.122} \\
\rowcolor{gray!10} \textbf{VoLoDSplat (Ours)} & \textbf{25.75} & \textbf{0.661} & \textbf{0.242} & \textbf{29.29} & \textbf{0.910} & \textbf{0.120} \\
\bottomrule
\end{tabular}
}
\end{table}

\subsubsection{Qualitative Results}
As depicted in \Cref{fig:qualitative_comp_indoor} and \Cref{fig:qualitative_comp_outdoor} uniform single-scale methods like VolSplat struggle with severe floaters and distortion. Conversely, by intrinsically decomposing the scene into frequency bands, VoLoDSplat allocates coarse Gaussians to smooth regions and sharply defined fine Gaussians to complex textures. This drastically reduces rendering artifacts and preserves high-frequency structural integrity.



\subsection{Rendering Efficiency and Computational Breakdown}
\label{subsec:efficiency}

\begin{figure}[htbp]
    \centering
    \includegraphics[width=0.9\linewidth]{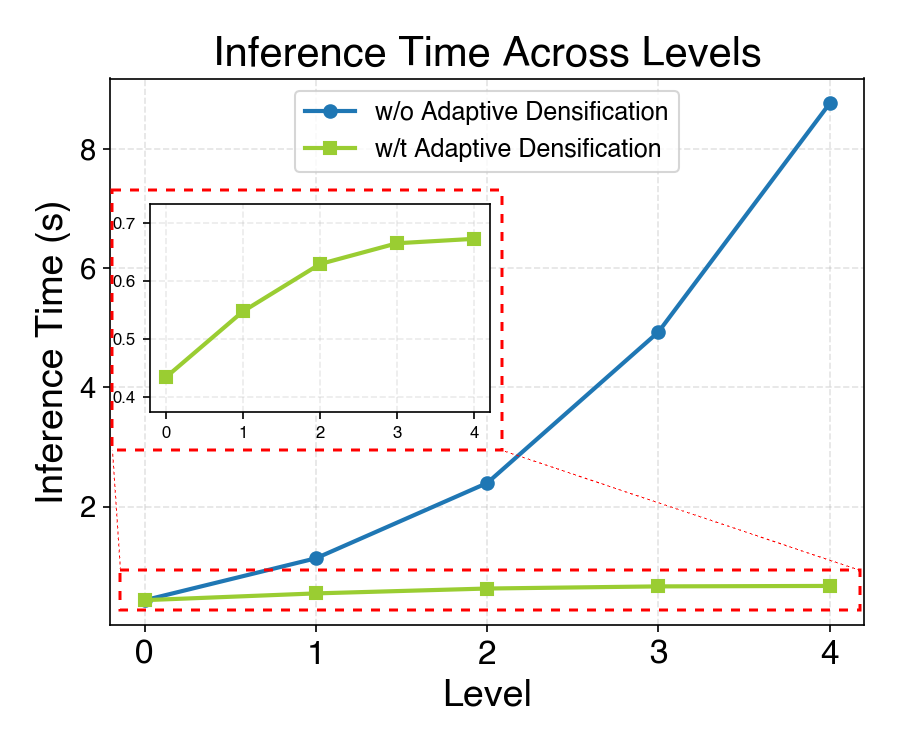}
    \caption{Computational Complexity Across Levels. Our work addresses the computational explosion when processing multi-level features in a single pass through our adaptive densification strategy. }
    \label{fig:level_abl}
\end{figure}

The critical advantage of our hierarchical structure emerges during real-time rendering. Standard feed-forward models force an overwhelming number of redundant primitives into the rasterizer. By truncating the rendering tree at coarser levels for distant regions, VoLoDSplat dynamically reduces the active Gaussian count 
, yielding a substantially higher and more stable rendering FPS in massive scenes, as shown in Table \ref{tab:latency_breakdown}.
\begin{table}[htbp]
\centering
\caption{\textbf{Rendering efficiency and latency breakdown on the MatrixCity Dataset using a single NVIDIA H800 GPU.} Compared to the state-of-the-art VolSplat (left), VoLoDSplat incurs a marginal initialization overhead during the forward pass to establish the hierarchy. This strategic investment, however, facilitates our adaptive LoD selection (middle) to prune over $56\%$ of redundant Gaussians relative to brute-force full-detail rendering (right). The resulting structural sparsity effectively alleviates the rendering bottleneck inherent in large-scale scenes, yielding a $25\%$ increase in FPS while maintaining high photometric fidelity.
}
\label{tab:latency_breakdown}
\resizebox{1\linewidth}{!}{
\begin{tabular}{lc|cccc}
\toprule
\textbf{Pipeline Stage} & \textbf{VolSplat} & \textbf{VoLoDSplat (level select)}  & \textbf{VoLoDSplat (full concat)} \\
\midrule
{Reconstruction Time $\downarrow$} & \textbf{0.25s} & {0.59s} & {0.59s} \\
\midrule
{PSNR $\uparrow$ } & {23.00} & {25.47} & \textbf{25.75}\\
{SSIM $\uparrow$ } & {0.562} & {0.638} & \textbf{0.661}\\

{FPS $\uparrow$ } & {258} & \textbf{284} & {269} \\
{Gaussians Count $\downarrow$ } & {393132} & \textbf{169857} & {477458}\\
\bottomrule
\end{tabular}
}
\end{table}
While VoLoDSplat requires $0.59$~s for the single forward reconstruction pass, compared to VolSplat's $0.25$~s, this overhead is well justified, as our method processes multi-level features in a single pass, whereas the baseline processes only one level. In fact, this inference time has been significantly reduced by our Entropy-Driven Adaptive Densification process, as illustrated in \Cref{fig:level_abl}. When processing all level features without entropy filtering, the inference time exhibits exponential complexity of $O(2^L N)$, where $N$ is the number of operations per level. In contrast, the adaptive densification process—which filters out single-point voxels and the last 20\% of entropy voxels—reduces the computational complexity to approximately $O(\log(L) N)$.


\subsection{Ablation Studies}
\label{subsec:ablation}

\subsubsection{Pareto Analysis of Entropy Threshold $\gamma$}
The entropy threshold $\gamma$ governs the spatial sparsity of our multi-level hierarchy. To systematically determine the optimal operating point, we plot the Rendering FPS and Gaussian Count versus PSNR, as shown in Table \ref{tab:entropy}. A lower $\gamma$ permits excessive densification, yielding marginal PSNR gains but crippling FPS. Conversely, an aggressively high $\gamma$ collapses the hierarchy into a coarse representation, degrading visual fidelity. Our empirically chosen $\gamma$ provides the optimal trade-off, enabling strict LoD generation. We also conduct an ablation study by disabling the adaptive densification strategy, wherein all multi-level features are processed in a single pass. The empirical results reveal that, absent adaptive densification, the Gaussian count undergoes an uncontrolled explosion, incurring excessive computational redundancy. Consequently, the intensified cross-level competition significantly deteriorates rendering performance.

\begin{table}[htbp]
\centering
\caption{Entropy Analysis. We evaluate the impact of entropy selection and our adaptive densification method. As the entropy threshold increases, the number of Gaussians grows while the image quality improves.}
\label{tab:entropy}
\resizebox{1\linewidth}{!}{
\begin{tabular}{ccc|cccc}
\toprule
\textbf{Entropy (Top-K)} & \textbf{Gaussian Count}$\downarrow$ & \textbf{FPS}$\uparrow$ & \textbf{PSNR}$\uparrow$  & \textbf{SSIM}$\uparrow$ & \textbf{LPIPS}$\downarrow$\\
\midrule
{w/o Adaptive Densification} & 1850582 & 114 & 29.74 & 0.922  & 0.097\\
\midrule
{$0.2$} & 348211 & 205 & 31.64 & 0.942 & 0.075\\
{$0.4$} & 380306 & 209 & 31.76 & 0.944 & 0.072\\
{$0.6$} & 404459 & 206 & 31.79 & 0.944 & 0.072\\
{$0.8$ (Ours)} & 428777 & 213 & 31.81 & 0.945  & 0.072\\

\bottomrule
\end{tabular}
}
\end{table}

\subsubsection{Residual LoD Representation Analysis}
To validate our multi-resolution alignment strategy, we evaluate the photometric quality by progressively incorporating feature levels from the coarsest ($L_0$) to the finest ($L_4$), as shown in Table~\ref{tab:level_of_detail}. Using only $L_0$ already provides a strong geometric foundation, achieving a PSNR of 31.33. As finer levels are progressively incorporated ($L_0 \dots L_4$), the reconstruction quality consistently improves, eventually reaching a PSNR of 31.81. This progressive improvement demonstrates that our multi-resolution alignment effectively mitigates cross-level competition among Gaussians, allowing finer levels to complement the coarse representation with high-frequency details. {Notably, the quantitative improvement gradually saturates beyond Level 2. This behavior is expected due to the residual nature of our representation: higher levels introduce only a small number of additional Gaussians and primarily focus on refining localized high-frequency details, which have a relatively limited impact on global quantitative metrics.}


\begin{table}[htbp]
\centering
\caption{Level-of-Details Analysis. We present the number of Gaussians, rendering efficiency, and rendering image quality across different levels. As the maximum level increases, image quality improves while the number of Gaussians grows. }
\label{tab:level_of_detail}
\resizebox{1\linewidth}{!}{
\begin{tabular}{c|ccc|cccc}
\toprule
\textbf{Max Level} & \textbf{Min Voxel Size} & \textbf{Gaussian Count}$\downarrow$ & \textbf{FPS}$\uparrow$ & \textbf{PSNR}$\uparrow$  & \textbf{SSIM}$\uparrow$ & \textbf{LPIPS}$\downarrow$\\
\midrule
{0} & {0.016} & 303051 & 253 & 31.33 & 0.940 & 0.077\\
{1} & {0.008} & 400498 & 222 & 31.78 & 0.944 & 0.072\\
{2} & {0.004} & 426694 & 203 & 31.81 & 0.945 & 0.072\\
{3} & {0.002} & 428689 & 200 & 31.81 & 0.945  & 0.072\\
{4 (Ours)} & {0.001} & 428777 & 193 & 31.81 & 0.945  & 0.072\\

\bottomrule
\end{tabular}
}
\end{table}

\subsubsection{Impact of Cross-level Aggregation (CLA)}
We implement a masked self-attention for Cross-level Aggregation (CLA). Disabling the Cross-level Aggregation (CLA) module restricts the Gaussian Decoder to processing multi-level Gaussians in isolation. Empirically, we observe a significant PSNR degradation of \textbf{0.5 dB}. These results validate that localized cross-level aggregation is indispensable for mitigating cross-level competition and ensuring structural consistency. However, applying window attention to a large number of voxel features is still time-consuming, which is the main factor constraining the efficiency of our method. Developing a more efficient approach for cross-level aggregation remains an interesting topic for future work.

{We also compare our method with HiSplat \cite{tang2025hisplat}, which sequentially performs decoding and feature aggregation across levels. To highlight the efficiency advantages of our parallel decoding and cross-level feature aggregation, we evaluate both reconstruction time and reconstruction quality, as shown in Table~\ref{tab:Abl_Cross-level}. The results show that, although our cross-level aggregation introduces a slight computational overhead, our method remains substantially faster than HiSplat's sequential decoding and aggregation scheme while maintaining better reconstruction quality.}

\begin{table}[htbp]
\centering
\caption{
We train and evaluate our framework (integrated with DA2 \cite{yang2024depth}) on the RE10K dataset, comparing configurations with and without cross-level aggregation. The resulting rendering quality demonstrate that the inclusion of cross-level aggregation yields significant performance gains over the baseline variant.
}
\label{tab:Abl_Cross-level}
\resizebox{0.9\linewidth}{!}{
\begin{tabular}{lcc|cccc}
\toprule
\textbf{Pipeline Stage}& \textbf{VolSplat}& {\textbf{HiSplat}} &  \textbf{Ours w/o CLA}  & \textbf{Ours with CLA} \\
\midrule
{Reconstruction Time $\downarrow$}& 0.40s & {1.28s} & \textbf{0.32s} & {0.69s} \\
\midrule
{PSNR $\uparrow$ }& 31.07 & {30.46} & {31.45} & \textbf{31.93}\\
{SSIM $\uparrow$ }& 0.942 & {0.932} & {0.942} & \textbf{0.947}\\
{LPIPS $\downarrow$ }& 0.074 & {0.076} & {0.075} & \textbf{0.070}\\

\bottomrule
\end{tabular}
}
\end{table}

%% file: secs/sec5_conclusion.tex
\section{Conclusion}
\label{sec:conclusion}

In this paper, we introduce \textbf{VoLoDSplat}, the first voxel-aligned feed-forward 3D Gaussian Splatting framework with inherent Level-of-Detail (LoD) representation capabilities. By identifying and eliminating the computational bottlenecks associated with dense multi-level feature processing, we propose an elegant Entropy-Driven Adaptive Densification strategy. This information-theoretic approach intelligently prunes low-variance regions, enabling tractable aggregation of sparse, hierarchical features. Coupled with a Cross-Level Aggregation mechanism and a residual multi-level alignment objective, VoLoDSplat resolves the severe aliasing and rendering efficiency bottlenecks that plague single-scale architectures. Extensive evaluations on both indoor and large-scale outdoor datasets demonstrate that VoLoDSplat not only achieves state-of-the-art photometric fidelity in a single forward pass but also unlocks unprecedented real-time rendering scalability for massive environments.




%% file: secs/secN_figures.tex
\begin{figure*}[htbp]
    \centering
    \includegraphics[width=\textwidth]{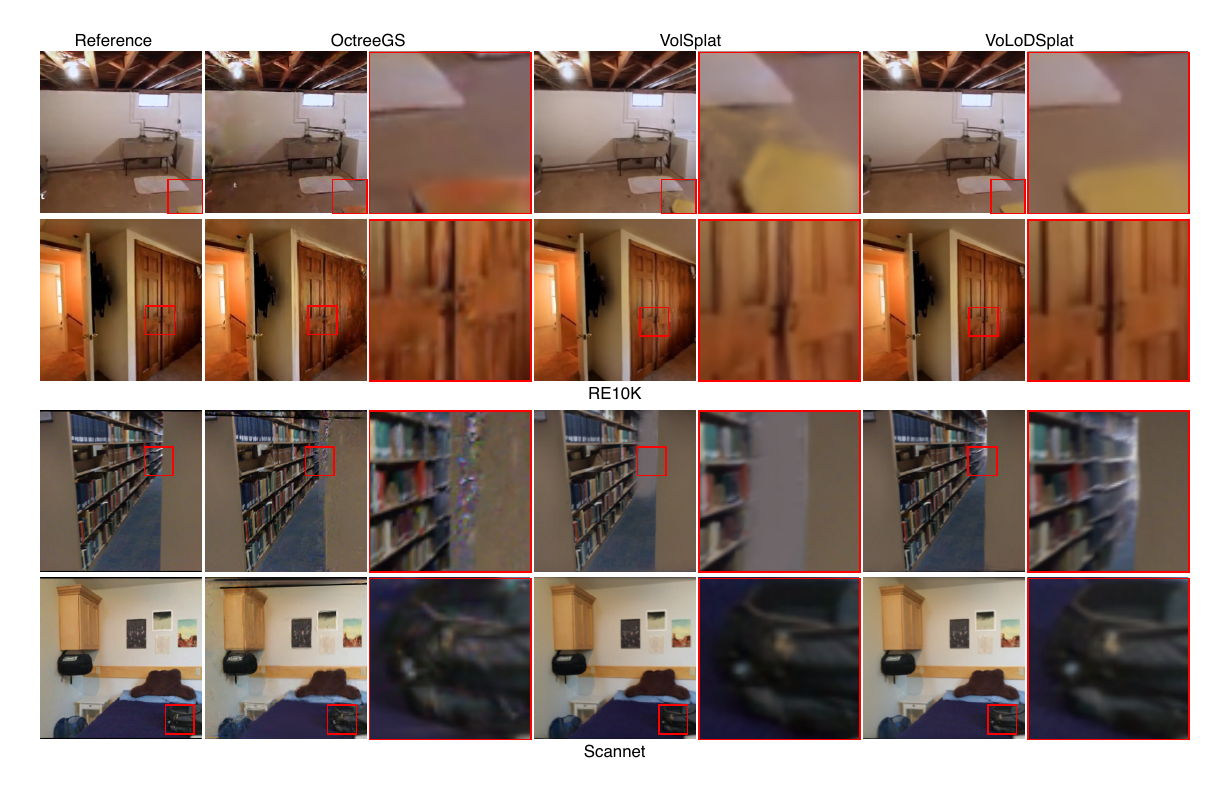}
    \caption{Qualitative comparison of novel view synthesis on indoor scenes. Compared to single-scale feed-forward baselines, VoLoDSplat significantly reduces floater artifacts in background regions while preserving crisp, high-frequency details in foreground structures.}
    \label{fig:qualitative_comp_indoor}
\end{figure*}

\begin{figure*}[htbp]
    \centering
    \includegraphics[width=\textwidth]{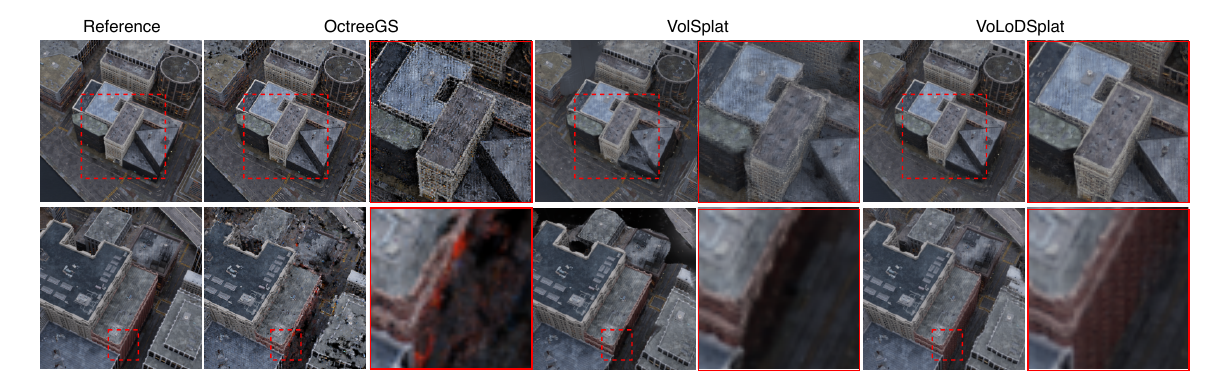}
    \caption{Qualitative comparison of novel view synthesis on outdoor scenes. Compared to single-scale feed-forward baselines, VoLoDSplat significantly reduces floater artifacts in background regions while preserving crisp, high-frequency details in foreground structures.}
    \label{fig:qualitative_comp_outdoor}
\end{figure*}

%% file: main.bib
@String(PAMI  = {IEEE Trans. Pattern Anal. Mach. Intell.})

@String(CVPR  = {IEEE Conf. Comput. Vis. Pattern Recog.})

@String(ICCV  = {Int. Conf. Comput. Vis.})

@String(ECCV  = {Eur. Conf. Comput. Vis.})

@String(NeurIPS = {Adv. Neural Inform. Process. Syst.})

@String(ICLR  = {Int. Conf. Learn. Represent.})

@String(TOG   = {ACM Trans. Graph.})

@article{Kerbl20233dgs,
    author = {Kerbl, Bernhard and Kopanas, Georgios and Leimkuehler, Thomas and Drettakis, George},
    title = {{3D} Gaussian Splatting for Real-Time Radiance Field Rendering},
    year = {2023},
    volume = {42},
    number = {4},
    journal = TOG,
    pages = {139:1-139:14}
}

@article{kerbl2024hierarhical,
    author = {Kerbl, Bernhard and Meuleman, Andreas and Kopanas, Georgios and Wimmer, Michael and Lanvin, Alexandre and Drettakis, George},
    title = {A Hierarchical 3D Gaussian Representation for Real-Time Rendering of Very Large Datasets},
    year = {2024},
    volume = {43},
    number = {4},
    journal = TOG,
    pages = {62:1-62:15}
}

@article{zhou2018realestate,
    author = {Zhou, Tinghui and Tucker, Richard and Flynn, John and Fyffe, Graham and Snavely, Noah},
    title = {Stereo Magnification: Learning View Synthesis using Multiplane Images},
    year = {2018},
    volume = {37},
    number = {4},
    journal = TOG,
    pages = {65:1-65:12}
}

@article{jiang2025AnySplat,
    author = {Jiang, Lihan and Mao, Yucheng and Xu, Linning and Lu, Tao and Ren, Kerui and Jin, Yichen and Xu, Xudong and Yu, Mulin and Pang, Jiangmiao and Zhao, Feng and Lin, Dahua and Dai, Bo},
    title = {{AnySplat}: Feed-forward 3D Gaussian Splatting from Unconstrained Views},
    year = {2025},
    volume = {44},
    number = {6},
    journal = TOG,
    pages = {257:1-257:16}
}

@article{seo2025flod,
    author = {Seo, Yunji and Choi, Young Sun and Son, HyunSeung and Uh, Youngjung},
    title = {{FLoD}: Integrating Flexible Level of Detail into 3D Gaussian Splatting for Customizable Rendering},
    year = {2025},
    journal = TOG,
    volume = {44},
    number = {4},
    pages = {112:1-112:16}
}

@inproceedings{wang2025vggt,
    title={{VGGT}: Visual Geometry Grounded Transformer},
    author={Wang, Jianyuan and Chen, Minghao and Karaev, Nikita and Vedaldi, Andrea and Rupprecht, Christian and Novotny, David},
    booktitle=CVPR,
    pages={5294--5306},
    year={2025}
}

@inproceedings{dai2017scannet,
    author={Dai, Angela and Chang, Angel X. and Savva, Manolis and Halber, Maciej and Funkhouser, Thomas and Nießner, Matthias},
    booktitle=CVPR, 
    title={{ScanNet}: Richly-Annotated 3D Reconstructions of Indoor Scenes}, 
    year={2017},
    pages={2432-2443}
}

@inproceedings{david2024pixelsplat,
    author = {Charatan, David and Li, Sizhe Lester and Tagliasacchi, Andrea and Sitzmann, Vincent},
    title = {{PixelSplat}: 3D Gaussian Splats from Image Pairs for Scalable Generalizable 3D Reconstruction},
    booktitle = CVPR,
    year = {2024},
    pages = {19457-19467}
}

@inproceedings{cordts2016cityscapes,
  title={The Cityscapes Dataset for Semantic Urban Scene Understanding},
  author={Cordts, Marius and Omran, Mohamed and Ramos, Sebastian and Rehfeld, Timo and Enzweiler, Markus and Benenson, Rodrigo and Franke, Uwe and Roth, Stefan and Schiele, Bernt},
  booktitle=CVPR,
  pages={3213--3223},
  year={2016}
}

@inproceedings{xu2025depthsplat,
  title={DepthSplat: Connecting Gaussian Splatting and Depth},
  author={Xu, Haofei and Peng, Songyou and Wang, Fangjinhua and Blum, Hermann and Barath, Daniel and Geiger, Andreas and Pollefeys, Marc},
  booktitle=CVPR,
  pages={16453--16463},
  year={2025}
}

@inproceedings{zhang2026sparssplat,
  title={SparseSplat: Towards Applicable Feed-Forward 3D Gaussian Splatting with Pixel-Unaligned Prediction},
  author={Zhang, Zicheng and Meng, Xiangting and Wu, Ke and Ding, Wenchao},
  booktitle=CVPR,
  year={2026}
}

@inproceedings{yu2024mip,
  title={Mip-Splatting: Alias-Free 3D Gaussian Splatting},
  author={Yu, Zehao and Chen, Anpei and Huang, Binbin and Sattler, Torsten and Geiger, Andreas},
  booktitle=CVPR,
  pages={19447--19456},
  year={2024}
}

@inproceedings{zhang2026diffusionharmonizer,
    title={DiffusionHarmonizer: Bridging Neural Reconstruction and Photorealistic Simulation with Online Diffusion Enhancer}, 
    author={Yuxuan Zhang and Katarína Tóthová and Zian Wang and Kangxue Yin and Haithem Turki and Riccardo de Lutio and Yen-Yu Chang and Or Litany and Sanja Fidler and Zan Gojcic},
    booktitle=CVPR,
    year={2026}
}

@inproceedings{chen2025longlrm,
    author = {Ziwen, Chen and Tan, Hao and Zhang, Kai and Bi, Sai and Luan, Fujun and Hong, Yicong and Fuxin, Li and Xu, Zexiang},
    title = {{Long-LRM}: Long-sequence Large Reconstruction Model for Wide-coverage Gaussian Splats},
    booktitle = ICCV,
    year = {2025},
    pages = {4349-4359}
}

@inproceedings{li2023matrixcity,
  title={{MatrixCity}: A large-scale city dataset for city-scale neural rendering and beyond},
  author={Li, Yixuan and Jiang, Lihan and Xu, Linning and Xiangli, Yuanbo and Wang, Zhenzhi and Lin, Dahua and Dai, Bo},
  booktitle=ICCV,
  pages={3205--3215},
  year={2023}
}

@inproceedings{liu2021infinite,
  title={Infinite Nature: Perpetual View Generation of Natural Scenes from a Single Image},
  author={Liu, Andrew and Tucker, Richard and Jampani, Varun and Makadia, Ameesh and Snavely, Noah and Kanazawa, Angjoo},
  booktitle=ICCV,
  pages={14458--14467},
  year={2021}
}

@inproceedings{yan2024street,
    title={Street Gaussians: Modeling Dynamic Urban Scenes with Gaussian Splatting}, 
    author={Yunzhi Yan and Haotong Lin and Chenxu Zhou and Weijie Wang and Haiyang Sun and Kun Zhan and Xianpeng Lang and Xiaowei Zhou and Sida Peng},
    booktitle=ECCV,
    year={2024},
    pages={156-173}
}

@inproceedings{liu2024citygaussian,
    author={Liu, Yang and Luo, Chuanchen and Fan, Lue and Wang, Naiyan and Peng, Junran and Zhang, Zhaoxiang},
    title={CityGaussian: Real-Time High-Quality Large-Scale Scene Rendering with Gaussians},
    year={2024},
    booktitle=ECCV,
    pages={265-282}
}

@inproceedings{chen2024mvsplat,
  title={{MVSplat}: Efficient 3D Gaussian Splatting from Sparse Multi-View Images},
  author={Chen, Yuedong and Xu, Haofei and Zheng, Chuanxia and Zhuang, Bohan and Pollefeys, Marc and Geiger, Andreas and Cham, Tat-Jen and Cai, Jianfei},
  booktitle=ECCV,
  pages={370-386},
  year={2024}
}

@inproceedings{zeng2025sss,
    author={Zeng, Xianming and Du, Sicong and Chen, Qifeng and Liu, Lizhe and Shu, Haoyu and Gao, Jiaxuan and Liu, Jiarun and Xu, Jiulong and Xu, Jianyun and Chen, Mingxia and Zhao, Yiru and Chen, Peng and Xue, Yapeng and Zhao, Chunming and Yang, Sheng and Li, Qiang},
    booktitle={IEEE/RSJ International Conference on Intelligent Robots and Systems (IROS)}, 
    title={Industrial-Grade Sensor Simulation via Gaussian Splatting: A Modular Framework for Scalable Editing and Full-Stack Validation}, 
    year={2025},
    pages={6264-6271},
}

@inproceedings{cheng2026clodgs,
    title={{CLoD-GS}: Continuous Level-of-Detail via 3D Gaussian Splatting}, 
    author={Zhigang Cheng and Mingchao Sun and Yu Liu and Zengye Ge and Luyang Tang and Mu Xu and Yangyan Li and Peng Pan},
    year={2026},
    booktitle=ICLR
}

@inproceedings{lin2025depth,
    title={Depth Anything 3: Recovering the Visual Space from Any Views}, 
    author={Haotong Lin and Sili Chen and Junhao Liew and Donny Y. Chen and Zhenyu Li and Guang Shi and Jiashi Feng and Bingyi Kang},
    year={2026},
    booktitle=ICLR
}

@inproceedings{li2025artdeco,
    title={ARTDECO: Towards Efficient and High-Fidelity On-the-Fly 3D Reconstruction with Structured Scene Representation},
    author={Li, Guanghao and Ren, Kerui and Xu, Linning and Zheng, Zhewen and Jiang, Changjian and Gao, Xin and Dai, Bo and Pu, Jian and Yu, Mulin and Pang, Jiangmiao},
    booktitle=ICLR,
    year={2026}
}

@article{ren2024octree,
  title={{Octree-GS}: Towards Consistent Real-time Rendering with {LOD}-Structured {3D} Gaussians},
  author={Ren, Kerui and Jiang, Lihan and Lu, Tao and Yu, Mulin and Xu, Linning and Ni, Zhangkai and Dai, Bo},
  year={2024},
  journal=PAMI
}

@inproceedings{wang2024freesplat,
    author = {Wang, Yunsong and Huang, Tianxin and Chen, Hanlin and Lee, Gim Hee},
    title = {{FreeSplat}: Generalizable 3D Gaussian Splatting towards Free-View Synthesis of Indoor Scenes},
    year = {2024},
    booktitle = NeurIPS,
    pages = {3409:1-3409:24}
}

@inproceedings{Kulhanek2025lodge,
    title = {{LODGE}: Level-of-Detail Large-Scale Gaussian Splatting with Efficient Rendering}, 
    author = {Jonas Kulhanek and Marie-Julie Rakotosaona and Fabian Manhardt and Christina Tsalicoglou and Michael Niemeyer and Torsten Sattler and Songyou Peng and Federico Tombari},
    year = {2025},
    booktitle = NeurIPS
}

@inproceedings{yang2024depth,
    title={Depth Anything V2}, 
    author={Lihe Yang and Bingyi Kang and Zilong Huang and Zhen Zhao and Xiaogang Xu and Jiashi Feng and Hengshuang Zhao},
    year = {2024},
    booktitle = NeurIPS
}

@article{nvidia2025cosmos,
    title={World Simulation with Video Foundation Models for Physical AI}, 
    author={NVIDIA and Ali, Arslan and Bai, Junjie and Bala, Maciej and Balaji, Yogesh and Blakeman, Aaron and Cai, Tiffany and Cao, Jiaxin and Cao, Tianshi and Cha, Elizabeth and others},
    journal={arXiv preprint arXiv:2511.00062},
    year={2025}
}

@article{wang2025volsplat,
    title={VolSplat: Rethinking Feed-Forward 3D Gaussian Splatting with Voxel-Aligned Prediction}, 
    author={Weijie Wang and Yeqing Chen and Zeyu Zhang and Hengyu Liu and Haoxiao Wang and Zhiyuan Feng and Wenkang Qin and Feng Chen and Zheng Zhu and Donny Y. Chen and Bohan Zhuang},
    journal={arXiv preprint arXiv:2509.19297},
    year={2025}
}

@article{guo2026matryoshka,
    title={Matryoshka Gaussian Splatting},
    author={Guo, Zhilin and Zhang, Boqiao and Aktas, Hakan and Fogarty, Kyle and Hu, Jeffrey and Aslan, Nursena Koprucu and Li, Wenzhao and Baykal, Canberk and Miao, Albert and Bengtson, Josef and others},
    journal={arXiv preprint arXiv:2603.19234},
    year={2026}
}

@article{ren2026m,
    title={$M^3$: Dense Matching Meets Multi-View Foundation Models for Monocular Gaussian Splatting SLAM},
    author={Ren, Kerui and Li, Guanghao and Jiang, Changjian and Xu, Yingxiang and Lu, Tao and Xu, Linning and Dong, Junting and Pang, Jiangmiao and Yu, Mulin and Dai, Bo},
    journal={arXiv preprint arXiv:2603.16844},
    year={2026}
}

@article{yu2026streetforward,
    title={StreetForward: Perceiving Dynamic Street with Feedforward Causal Attention}, 
    author={Zhongrui Yu and Zhao Wang and Yijia Xie and Yida Wang and Xueyang Zhang and Yifei Zhan and Kun Zhan},
    year={2026},
    journal={arXiv preprint arXiv:2603.19552}
}

@article{he2026dynamicvggt,
  title={DynamicVGGT: Learning Dynamic Point Maps for 4D Scene Reconstruction in Autonomous Driving}, 
  author={Zhuolin He and Jing Li and Guanghao Li and Xiaolei Chen and Jiacheng Tang and Siyang Zhang and Zhounan Jin and Feipeng Cai and Bin Li and Jian Pu and Jia Cai and Xiangyang Xue},
  year={2026},
  journal={arXiv preprint arXiv:2603.08254}
}

@inproceedings{tang2025hisplat,
  title={Hisplat: Hierarchical 3d gaussian splatting for generalizable sparse-view reconstruction},
  author={Tang, Shengji and Ye, Weicai and Ye, Peng and Lin, Weihao and Zhou, Yang and Chen, Tao and Ouyang, Wanli},
  booktitle={International Conference on Learning Representations},
  volume={2025},
  pages={48436--48449},
  year={2025}
}

@inproceedings{chen2024lara,
  title={Lara: Efficient large-baseline radiance fields},
  author={Chen, Anpei and Xu, Haofei and Esposito, Stefano and Tang, Siyu and Geiger, Andreas},
  booktitle={European conference on computer vision},
  pages={338--355},
  year={2024},
  organization={Springer}
}

@inproceedings{chen2021mvsnerf,
  title={Mvsnerf: Fast generalizable radiance field reconstruction from multi-view stereo},
  author={Chen, Anpei and Xu, Zexiang and Zhao, Fuqiang and Zhang, Xiaoshuai and Xiang, Fanbo and Yu, Jingyi and Su, Hao},
  booktitle={2021 IEEE/CVF international conference on computer vision (ICCV)},
  pages={14104--14113},
  year={2021},
  organization={IEEE}
}

@inproceedings{yu2021pixelnerf,
  title={pixelnerf: Neural radiance fields from one or few images},
  author={Yu, Alex and Ye, Vickie and Tancik, Matthew and Kanazawa, Angjoo},
  booktitle={2021 IEEE/CVF Conference on Computer Vision and Pattern Recognition (CVPR)},
  pages={4576--4585},
  year={2021},
  organization={IEEE}
}
